\documentclass[11pt]{article}
\usepackage[margin=1in]{geometry}
\usepackage{booktabs}
\usepackage{amsmath}
\usepackage{microtype}
\usepackage[numbers]{natbib}
\usepackage[hidelinks]{hyperref}
\usepackage{enumitem}
\usepackage{float}
\usepackage{pgfplots}
\pgfplotsset{compat=1.17}
\definecolor{cbase}{HTML}{8A8A8A}\definecolor{cone}{HTML}{257DE0}\definecolor{ctwo}{HTML}{F47230}
\setlist{itemsep=2pt,topsep=4pt}

\title{Autonomous Self-Optimization of a Variable-Loop Transformer}
\author{%
  Canyon Grey Dell'Omo\\[2pt]
  \normalsize \today
}
\date{}

\begin{document}
\maketitle

\begin{abstract}
A variable-loop transformer can run its shared middle layers more or fewer times on the same weights, trading compute for
quality at inference. We ask whether such a model can use that dial on itself: spend idle compute at high depth on tasks it
writes and checks itself, then fold the checked results back into its own weights, with no teacher model and no human data.
We study this on the open 26B-parameter TML-d24-varloop-research model with a small low-rank update (3.3M parameters) to the
attention of the looped layers. Three findings. (1)~On reasoning drills the model invents and writes generator and checker
programs for, practising at 3 passes raises 1-pass accuracy on held-out instances from 240 to 337 of 520 without hurting 3
passes; controls show the gain needs both the deeper teacher and the checker, and it does not carry to drill types that were
not practised. (2)~On hard programming problems the model sets for itself, with a brute-force reference as the judge and
repeated sampling as the teacher, one round of practice raises first-try accuracy at 3 passes on a trusted outside set of 208
LeetCode problems from 41.2\% to 45.0\% at unchanged inference cost, and on the model's own held-out problems from 25.9\% to
36.0\%; a second training seed gives the same result on both tests. (3)~The gain does not compound. Four designs for a second round (the
same problems with more attempts and repair loops, more training on the old data, fresh harder problems with long attempts,
and fresh problems keeping only the model's unedited answers) all stay at the level of the first round. On this setup,
self-practice behaves as a one-time tune-up rather than a learning loop. We release the code and the model-written tasks.
\end{abstract}

\section{Introduction}

Looped language models reuse a block of layers several times per token. When the number of passes can be chosen at inference
time, one set of weights offers a range of cost and quality: fewer passes are cheaper, more passes are better. That makes
a simple idea available. The same model, run deeper or sampled many times, is a stronger problem solver than itself run
shallow and once. If it has spare time, it can act as its own teacher.

We call this the \emph{night shift}: while nobody is using a local model, it writes practice tasks, solves them the
expensive way, checks the answers with programs, and trains on what passed, so that the cheap first attempt the next day is
better. Nothing outside the model is involved except a Python interpreter.

Recent work has shown that deeper passes of a looped model can teach its shallower passes
\cite{chen2026recurrence,wang2026loopopd,seo2026fluent}. Those methods take their questions from existing datasets and use
no correctness filter. Self-generated, interpreter-verified programming practice for ordinary language models goes back to
\citet{haluptzok2022}. We combine the two on a production-scale variable-loop model and ask three questions:

\begin{enumerate}
\item Can the model author its own practice, tasks and checkers included, and benefit from it?
\item Is the benefit an efficiency gain only (shallow catches up with deep), or can the ceiling move (deep gets better too)?
\item Does it compound over rounds?
\end{enumerate}

Our answers are yes, both, and no. The third answer is the main limitation of the method, and we report it in the same
detail as the positive results.

\paragraph{Contributions.}
\begin{itemize}
\item A checker-gated self-practice recipe for a variable-loop model in which the model writes the tasks and the programs
that generate and grade them, with controls that isolate the role of the deeper teacher and of the checker
(Section~\ref{sec:drills}).
\item A hard-problem variant for code in which correctness is judged against a slow brute-force reference the model writes,
so the model can set problems it cannot solve on a first try, and repeated sampling is the teacher
(Section~\ref{sec:hard}). One round improves first-try accuracy at full depth on an outside test.
\item A negative result with four second-round designs, including fresh problems pitched at the model's own failure level
(Section~\ref{sec:rounds}).
\end{itemize}

\section{Related work}

\paragraph{Deep-to-shallow self-distillation in looped models.}
\citet{chen2026recurrence} retrofit a 1B model with a shared recurrent block, generate greedy continuations at greater depth
and train the block through a single pass, explicitly without reference answers or correctness filtering; one-pass accuracy
on math benchmarks improves. \citet{wang2026loopopd} distil the terminal loop of Ouro models into an intermediate loop with
an on-policy reverse-KL loss on an existing math dataset, and refresh the teacher as training proceeds.
\citet{seo2026fluent} distil the final-loop prediction into earlier loops with an anchor on the final loop and a learned exit
gate, for control policies and language models. \citet{chen2026seopd} do the analogous thing across the thinking and
non-thinking modes of an ordinary model. In all four the questions come from existing data and the targets are not checked.
Our drill experiments confirm the core effect on a different, much larger model and add two things: the tasks and checkers
are written by the model, and a control shows that without the checker-plus-depth combination the effect disappears or turns
harmful (Section~\ref{sec:controls}).

\paragraph{Self-generated, verified programming practice.}
\citet{haluptzok2022} have a language model generate programming puzzles, sample many candidate solutions, keep those the
Python interpreter verifies, and fine-tune on them; test accuracy more than doubles. They also report a second iteration
with only small further gains and note that performance ``may have plateaued''. Our hard-coding experiment is in this
tradition, with differences in setting: a variable-loop model where depth is part of the teacher, problems whose judge is a
brute-force reference plus a time limit rather than a self-verifying puzzle, and evaluation of first-try accuracy at fixed
inference cost. Our second-round result agrees with theirs and extends it: the plateau persists when the second round uses
new, harder problems.

\section{Setup}

\paragraph{Model.} We use TML-d24-varloop-research \cite{tml2026varloop}, a 24-layer decoder-only transformer with sparse
mixture-of-experts feed-forward layers and 26.4B parameters, released with open weights under Apache~2.0. The middle 12 layers
(6--17) run a variable number of times with shared weights; the model was trained with 1 to 5 passes. According to the model
card, 3.4B parameters are active per token at 1 pass and 5.4B at 3 passes. The card also states that 3 passes dominated the
later stages of training and that performance at other pass counts may understate what a model trained for them could reach.
This matters for interpreting our 1-pass gains: part of what practice recovers at 1 pass may be this known deficit.

\paragraph{Serving and scoring.} We serve the unmodified checkpoint with SGLang, one server per pass count, low reasoning
effort, and a 4,000-token reply cap unless stated. A reply counts only if it finishes within the cap and passes the task's
checker. The server is not deterministic at temperature~0: about a quarter of individual answers on hard problems flip
between identical runs, and totals move by a few tasks. We therefore repeat scoring runs (three or four per condition) and
report per-problem differences in pass rate with standard errors.

\paragraph{Update.} All training uses the same small update: rank-16 LoRA on the attention projections (q, k, v, o) of the
looped layers, 48 matrices and 3.3M trainable parameters, learning rate $2\times10^{-4}$, hard-label loss on the model's own
reasoning and answer for checked-correct replies. Each training step runs the forward pass at 1 or 3 passes chosen at
random. The adapter is merged into the weights (a relative change of roughly 1\%) and the merged model is served exactly as
the original. A later round can start from an earlier round's merged weights.

\paragraph{Sandbox.} All model-written code (task generators, checkers, brute-force references, candidate solutions) runs
in a restricted subprocess with CPU and memory limits and a deny-list of imports and calls.

\section{Self-written drills: shallow catches up with deep}
\label{sec:drills}

\subsection{Method}
The model is asked for ideas for reasoning drills that are checkable by program, then writes two Python functions for each:
\texttt{make(rng)}, which produces a question, and \texttt{check(question, answer)}. A drill is kept if its programs run,
are repeatable, vary their outputs, and separate pass counts on a probe (3 passes solves a fair share, 1 pass fewer). In the
first full round 13 drill types survive. For each, fresh instances are solved at 3 passes; replies that pass the checker
become training rows. Held-out instances of the same drill types are never trained on.

\subsection{Results}
Table~\ref{tab:drills} shows the main round. 1-pass accuracy on held-out instances rises from 240 to 337 of 520 (a second
training seed gives 325), while 3-pass accuracy is unchanged. Repeated scoring of the same model moves these totals by
about $\pm3$. Because some 1-pass failures are replies that hit the token cap, we rescored with a 12,000-token cap: the
gain remains (275 to 339), so roughly two thirds of it is not a cap effect.

\begin{table}[h]
\centering
\begin{tabular}{lcc}
\toprule
Held-out drill instances (520) & 1 pass & 3 passes \\
\midrule
Untrained & 240 & 482 \\
Self-practice, 3-pass teacher, checker gate & 337 & 489 \\
\quad second seed & 325 & 488 \\
\midrule
Control: train at 3 passes only & 224 & -- \\
Control: 1-pass teacher (same checker) & 244 & 373 \\
\bottomrule
\end{tabular}
\caption{Model-written drills. Counts of held-out instances answered correctly within the cap.}
\label{tab:drills}
\end{table}

\subsection{Controls}
\label{sec:controls}
\emph{Training at 3 passes only} on the same rows gives no 1-pass gain (224), so the effect is not generic fine-tuning on the
drill format: the update has to be applied through the shallow computation. \emph{Using the 1-pass model as its own
teacher}, with the same checker, gives no 1-pass gain (244) and damages 3 passes, on the drills (482 to 373) and on a
separate nine-family benchmark of 720 tasks (641 to 580). Checked answers from the shallow model are a biased
sample of what it already does; training on them narrows the model. An earlier round that trained through 1 pass only
showed the same kind of damage at 3 passes; mixing 1 and 3 passes during training removed it.

\subsection{Transfer}
A broader round kept 38 drill types of 77 proposed, practised 29 and held 9 types out entirely. On practised types 1-pass
accuracy rose from 301 to 391 of 696. On the 9 never-practised types it did not move (122 to 119 of 216). The gain is
specific to the kinds of task practised. We also ran the same recipe on easy, self-set programming exercises: replies became
22--31\% shorter with no detectable change in accuracy (HumanEval and MBPP combined: 478 to 486 of 591 at 1 pass), though an
audit judged that experiment underpowered, with most training rows already solvable at 1 pass.

\section{Hard self-set programming problems: the ceiling moves once}
\label{sec:hard}

Drills that 3 passes already solves can only pull 1 pass up towards 3 passes. To move the 3-pass ceiling the model needs
problems it fails at full depth, which raises the question of how to check an answer to a problem the model cannot solve.

\subsection{Method}
The model is asked for competitive-programming-style problems it would expect to get wrong on a first attempt. For each it
writes a problem statement, a slow but obviously correct brute-force solution, and generators for small and large inputs. A
candidate solution passes if it matches the brute force on up to 40 small inputs and finishes the large inputs inside a CPU
limit. A problem is kept if the programs run repeatably, the outputs vary, the brute force passes its own small inputs, and
a do-nothing function fails. Of 436 kept problems, 327 are for practice and 109 are held out; on 406 the brute force is too
slow for the large inputs, so a passing solution must be more efficient than the reference.

The teacher is search: 8 independent attempts per practice problem at 3 passes and temperature 0.8, with no feedback
between attempts, so every winner is a valid first-try example. The untrained model solves 102 of 327 practice problems on
a first try at 3 passes; search solves 175, of which 75 were failed by the first try. Up to 4 of the shortest winners per
problem (554 rows) are used for training.

\subsection{Results on the model's own held-out problems}

\begin{table}[h]
\centering
\begin{tabular}{lcccc}
\toprule
 & \multicolumn{2}{c}{Mean passes of 109} & \multicolumn{2}{c}{Per-problem change (points)} \\
 & 1 pass & 3 passes & 1 pass & 3 passes \\
\midrule
Untrained & 9.8 & 28.2 & & \\
Night 1, seed 0 & 14.0 & 39.2 & $+3.9\pm1.6$ & $+10.1\pm2.7$ \\
Night 1, seed 1 & 15.8 & 37.8 & $+5.5\pm1.9$ & $+8.7\pm2.1$ \\
Night 1, small dose (2 epochs, 2 winners) & 12.2 & 35.8 & $+2.3\pm1.3$ & $+6.9\pm2.5$ \\
\bottomrule
\end{tabular}
\caption{First-try accuracy on 109 held-out self-set problems, four scoring runs each, 4,000-token cap. $\pm$ is one
standard error of the per-problem difference from untrained.}
\label{tab:held}
\end{table}

With a 12,000-token cap at 3 passes the direction is the same but not clear of run-to-run noise (untrained 44, 52, 48 of 109
across three runs; trained 52, 52, 55). HumanEval and MBPP do not change.

An audit of this experiment found that the self-written judges are weak in specific ways: on roughly 45\% of problems the
large inputs are only timed, not compared; about a quarter of sampled training rows were slow solutions that passed anyway;
and 13--16\% of held-out problems are near-duplicates of practice problems, accounting for about a quarter of the gain. No
leakage of held-out problems into training was found. The numbers in Table~\ref{tab:held} should be read as an upper bound.

\subsection{Results on a trusted outside test}
We therefore scored the same models on the test split of a public LeetCode dataset \cite{leetcodedataset}, using the
dataset's own tests, keeping the 208 problems whose reference solution passes our scorer.

\begin{table}[h]
\centering
\begin{tabular}{lcccc}
\toprule
 & \multicolumn{2}{c}{Mean passes of 208} & \multicolumn{2}{c}{Per-problem change (points)} \\
 & 1 pass & 3 passes & 1 pass & 3 passes \\
\midrule
Untrained & 50.3 & 85.7 & & \\
Night 1, seed 0 & 55.0 & 93.7 & $+2.2\pm1.4$ & $+3.8\pm1.6$ \\
Night 1, seed 1 & 55.0 & 95.7 & $+2.2\pm1.4$ & $+4.8\pm1.7$ \\
\bottomrule
\end{tabular}
\caption{LeetCode, three scoring runs each, 4,000-token cap. $\pm$ is one standard error of the per-problem difference from untrained.}
\label{tab:lc}
\end{table}

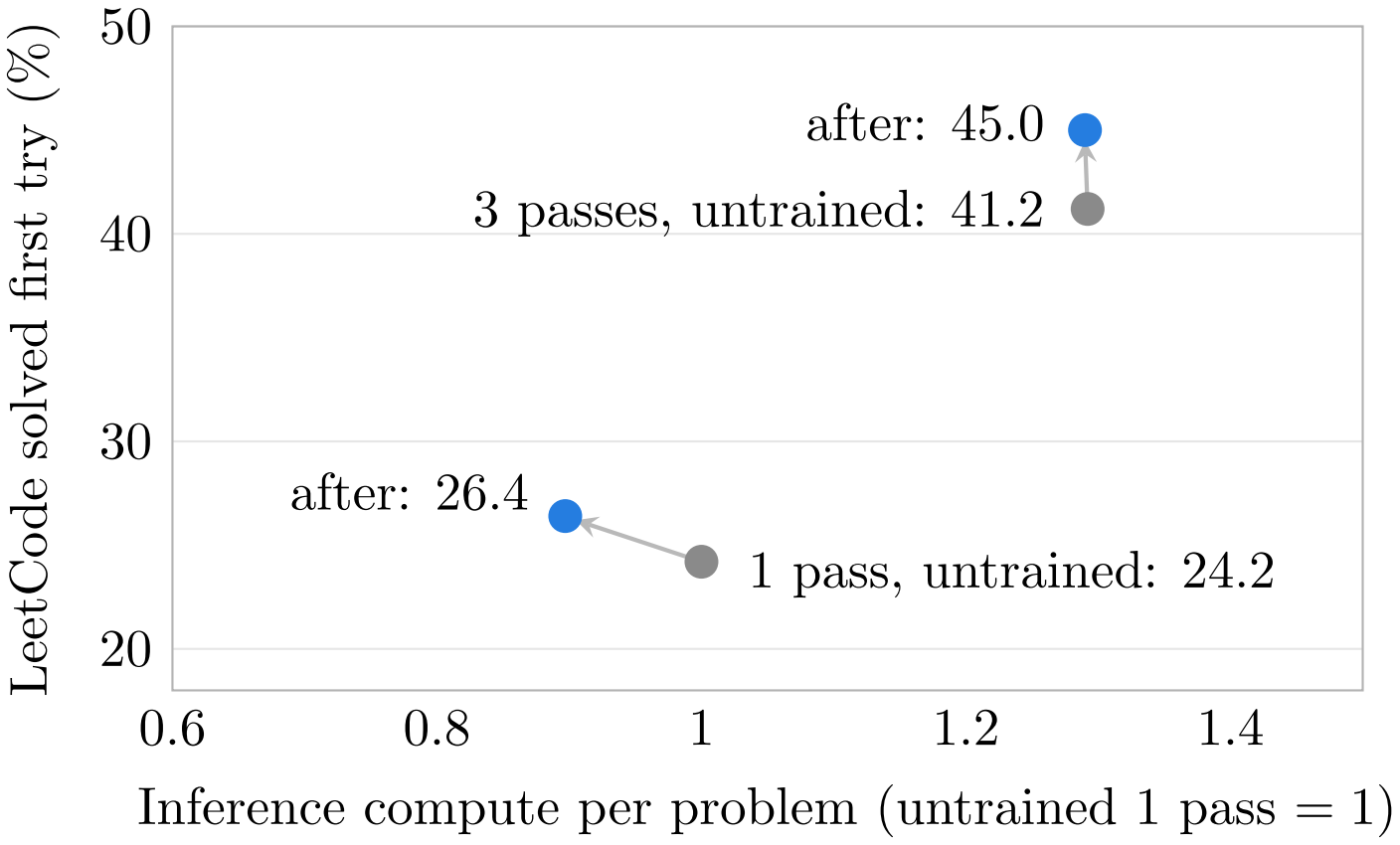
\begin{figure}[H]
\centering
\begin{tikzpicture}
\begin{axis}[width=9.5cm,height=6cm,xmin=0.6,xmax=1.5,ymin=18,ymax=50,
  xlabel={Inference compute per problem (untrained 1 pass $=1$)},ylabel={LeetCode solved first try (\%)},
  label style={font=\small},tick label style={font=\small},ymajorgrids,grid style={gray!20},axis line style={gray!60},tick style={draw=none}]
\draw[gray!55,line width=0.8pt,-stealth] (axis cs:1.000,24.2)--(axis cs:0.905,26.2);
\draw[gray!55,line width=0.8pt,-stealth] (axis cs:1.292,41.2)--(axis cs:1.290,44.5);
\addplot[only marks,mark=*,mark size=3pt,cbase] coordinates {(1.000,24.2) (1.292,41.2)};
\addplot[only marks,mark=*,mark size=3pt,cone] coordinates {(0.897,26.4) (1.290,45.0)};
\node[font=\small,anchor=west] at (axis cs:1.02,23.6) {1 pass, untrained: 24.2};
\node[font=\small,anchor=east] at (axis cs:0.885,27.6) {after: 26.4};
\node[font=\small,anchor=east] at (axis cs:1.275,41.0) {3 passes, untrained: 41.2};
\node[font=\small,anchor=east] at (axis cs:1.275,45.4) {after: 45.0};
\end{axis}
\end{tikzpicture}
\caption{Score against inference compute on 208 LeetCode problems, before (grey) and after (blue) one round of self-practice.
Compute is mean reply tokens times the parameters active per token at that pass count (3.4B at 1 pass, 5.4B at 3 passes),
relative to the untrained model at 1 pass. At 3 passes the score rises at the same compute; at 1 pass it rises slightly
while replies get about 10\% shorter.}
\label{fig:cost}
\end{figure}

The 3-pass gain is concentrated in medium problems ($+6.2\pm3.0$ points on 92 problems for seed 0, $+5.4\pm3.1$ for seed 1). Hard problems barely move; most
replies to them hit the token cap. Mean reply length at 3 passes is unchanged (about 2,490 tokens before and after), so the
gain comes at the same inference cost (Figure~\ref{fig:cost}): the same weights' size, the same number of passes, the same number of tokens.
At 1 pass replies are about 10\% shorter. The two independently trained night-1 seeds agree (Table~\ref{tab:lc}). Every model trained in
Section~\ref{sec:rounds} starts from the seed-0 weights and retains a gain of 3.4 to 4.6 points over untrained on this
test, so the gain also survives further training.

\section{A second night does not compound}
\label{sec:rounds}

We tried four designs for a second round, each trained from the night-1 weights with the same recipe.

\paragraph{Night 2: same problems, harder search.} The night-1 model makes 8 fresh attempts per practice problem, up to 24
on problems still unsolved, and then enters repair loops on finished wrong answers: it is shown the failing input and the
expected output (or ``too slow'') for up to three turns. A repaired answer is not a first-try example, so the model writes,
from scratch, the reasoning that leads to the repaired code, and that pair becomes the training row. Winners for a problem
must agree with each other on the large inputs. The trained model solved 181 practice problems in 8 attempts against 175
for the untrained model; 2,128 further attempts added 12 problems and 97 repair chains added 9. On 76 of the 121 problems
still unsolved every attempt had run out of tokens.

\paragraph{Control: more training.} The same number of additional epochs on the night-1 data.

\paragraph{Night 3: fresh problems at the model's failure level.} The night-1 model writes new problems. The prompt shows it
which of the previous problems it now solves on nearly every attempt, which it solves occasionally, and which it never
solved, and asks for problems at the middle level or slightly harder. Of 1,005 written, 827 pass the filters. The model
takes one first try at each (311 pass) and only the 516 failures go to search, now with a 12,000-token cap and 6 attempts.
Search solves 274 of them and repair loops 43 more; 488 winning attempts are longer than 4,000 tokens. Winners too long to
train on are rewritten short in the same way as repaired answers. The training set is 605 rows from 301 problems, all new
and all failed on a first try; 288 of the rows are rewritten.

\paragraph{Night 3, plain rows.} The same, keeping only the 317 rows (147 problems) that are the model's own unedited
replies.

\begin{table}[h]
\centering
\begin{tabular}{lcccc}
\toprule
 & \multicolumn{2}{c}{LeetCode (208)} & \multicolumn{2}{c}{Own held-out (109)} \\
 & 1 pass & 3 passes & 1 pass & 3 passes \\
\midrule
Untrained & 50.3 & 85.7 & 9.8 & 28.2 \\
Night 1 & 55.0 & 93.7 & 14.0 & 39.2 \\
\midrule
Night 2 (same problems) & 57.0 & 92.7 & 15.5 & 36.8 \\
Control (more training) & 58.0 & 93.3 & 12.2 & 38.8 \\
Night 3 (fresh, half rewritten) & 53.7 & 92.7 & 10.8 & 34.8 \\
Night 3, plain rows & 59.7 & 95.3 & 16.2 & 37.5 \\
\bottomrule
\end{tabular}
\caption{Mean first-try passes. No second-round design separates from night 1.}
\label{tab:rounds}
\end{table}

\begin{table}[h]
\centering
\begin{tabular}{lcccc}
\toprule
Change from night 1 (points) & \multicolumn{2}{c}{LeetCode} & \multicolumn{2}{c}{Own held-out} \\
 & 1 pass & 3 passes & 1 pass & 3 passes \\
\midrule
Night 2 & $+1.0\pm1.5$ & $-0.5\pm1.5$ & $+1.5\pm1.8$ & $-2.1\pm2.4$ \\
Control & $+1.4\pm1.5$ & $-0.2\pm1.4$ & $-1.8\pm2.3$ & $-0.6\pm2.3$ \\
Night 3 & $-0.6\pm1.3$ & $-0.5\pm1.5$ & $-3.7\pm1.8$ & $-3.7\pm2.5$ \\
Night 3, plain rows & $+2.2\pm1.5$ & $+0.8\pm1.5$ & $+1.8\pm2.0$ & $-2.1\pm2.0$ \\
\bottomrule
\end{tabular}
\caption{Per-problem difference in pass rate against the night-1 model (three runs each), $\pm$ one standard error.}
\label{tab:paired}
\end{table}

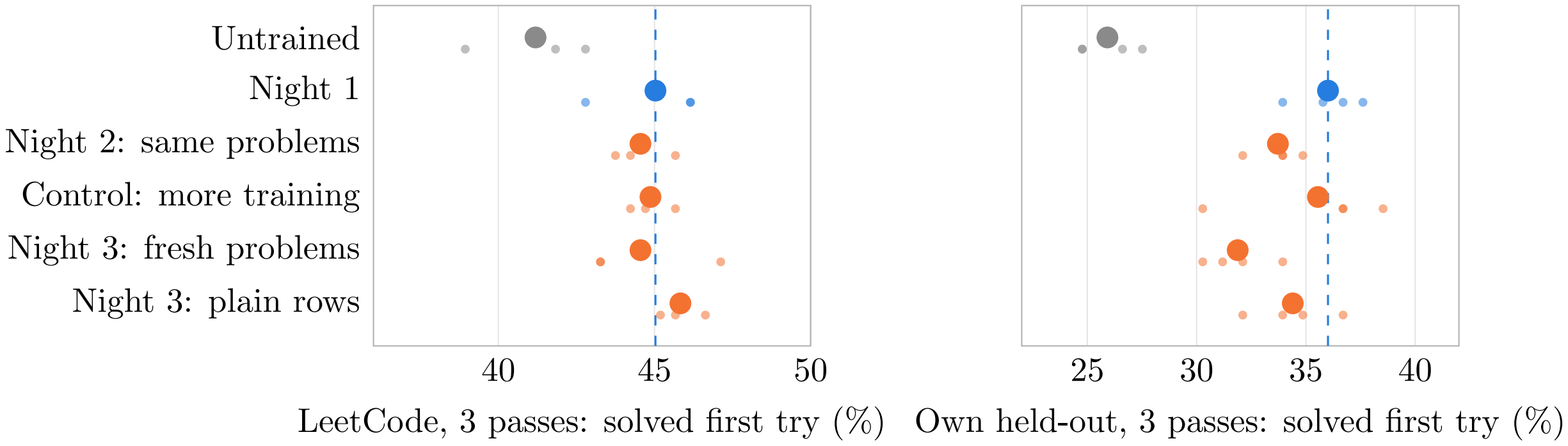
\begin{figure}[H]
\centering
\begin{tikzpicture}
\begin{axis}[width=6.1cm,height=5.1cm,xmin=36,xmax=50,ymin=0.2,ymax=6.6,ytick={1,2,3,4,5,6},yticklabels={{Night 3: plain rows},{Night 3: fresh problems},{Control: more training},{Night 2: same problems},{Night 1},{Untrained}},xlabel={LeetCode, 3 passes: solved first try (\%)},xlabel style={font=\small},tick label style={font=\small},xmajorgrids,grid style={gray!20},axis line style={gray!60},tick style={draw=none},]
\draw[cone,dashed,line width=0.6pt] (axis cs:45.03,0.2)--(axis cs:45.03,6.6);
\addplot[only marks,mark=*,mark size=1.1pt,cbase,opacity=0.55] coordinates {(41.83,5.78) (38.94,5.78) (42.79,5.78)};
\addplot[only marks,mark=*,mark size=3pt,cbase] coordinates {(41.19,6)};
\addplot[only marks,mark=*,mark size=1.1pt,cone,opacity=0.55] coordinates {(42.79,4.78) (46.15,4.78) (46.15,4.78)};
\addplot[only marks,mark=*,mark size=3pt,cone] coordinates {(45.03,5)};
\addplot[only marks,mark=*,mark size=1.1pt,ctwo,opacity=0.55] coordinates {(44.23,3.78) (45.67,3.78) (43.75,3.78)};
\addplot[only marks,mark=*,mark size=3pt,ctwo] coordinates {(44.55,4)};
\addplot[only marks,mark=*,mark size=1.1pt,ctwo,opacity=0.55] coordinates {(44.71,2.78) (45.67,2.78) (44.23,2.78)};
\addplot[only marks,mark=*,mark size=3pt,ctwo] coordinates {(44.87,3)};
\addplot[only marks,mark=*,mark size=1.1pt,ctwo,opacity=0.55] coordinates {(43.27,1.78) (43.27,1.78) (47.12,1.78)};
\addplot[only marks,mark=*,mark size=3pt,ctwo] coordinates {(44.55,2)};
\addplot[only marks,mark=*,mark size=1.1pt,ctwo,opacity=0.55] coordinates {(46.63,0.78) (45.19,0.78) (45.67,0.78)};
\addplot[only marks,mark=*,mark size=3pt,ctwo] coordinates {(45.83,1)};
\end{axis}
\begin{axis}[width=6.1cm,height=5.1cm,xmin=22,xmax=42,ymin=0.2,ymax=6.6,ytick={1,2,3,4,5,6},yticklabels={{},{},{},{},{},{}},xlabel={Own held-out, 3 passes: solved first try (\%)},xlabel style={font=\small},tick label style={font=\small},xmajorgrids,grid style={gray!20},axis line style={gray!60},tick style={draw=none},at={(6.7cm,0)},]
\draw[cone,dashed,line width=0.6pt] (axis cs:36.01,0.2)--(axis cs:36.01,6.6);
\addplot[only marks,mark=*,mark size=1.1pt,cbase,opacity=0.55] coordinates {(27.52,5.78) (26.61,5.78) (24.77,5.78) (24.77,5.78)};
\addplot[only marks,mark=*,mark size=3pt,cbase] coordinates {(25.92,6)};
\addplot[only marks,mark=*,mark size=1.1pt,cone,opacity=0.55] coordinates {(36.70,4.78) (35.78,4.78) (33.94,4.78) (37.61,4.78)};
\addplot[only marks,mark=*,mark size=3pt,cone] coordinates {(36.01,5)};
\addplot[only marks,mark=*,mark size=1.1pt,ctwo,opacity=0.55] coordinates {(33.94,3.78) (32.11,3.78) (33.94,3.78) (34.86,3.78)};
\addplot[only marks,mark=*,mark size=3pt,ctwo] coordinates {(33.72,4)};
\addplot[only marks,mark=*,mark size=1.1pt,ctwo,opacity=0.55] coordinates {(36.70,2.78) (38.53,2.78) (30.28,2.78) (36.70,2.78)};
\addplot[only marks,mark=*,mark size=3pt,ctwo] coordinates {(35.55,3)};
\addplot[only marks,mark=*,mark size=1.1pt,ctwo,opacity=0.55] coordinates {(31.19,1.78) (33.94,1.78) (30.28,1.78) (32.11,1.78)};
\addplot[only marks,mark=*,mark size=3pt,ctwo] coordinates {(31.88,2)};
\addplot[only marks,mark=*,mark size=1.1pt,ctwo,opacity=0.55] coordinates {(36.70,0.78) (34.86,0.78) (33.94,0.78) (32.11,0.78)};
\addplot[only marks,mark=*,mark size=3pt,ctwo] coordinates {(34.40,1)};
\end{axis}
\end{tikzpicture}
\caption{No second-round design moves past night 1. Large dots are means, small dots single scoring runs; the dashed line marks the night-1 mean. Grey: untrained. Blue: one round of self-practice. Orange: second rounds trained from the night-1 weights.}
\label{fig:rounds}
\end{figure}

No design improves on night 1 (Tables~\ref{tab:rounds} and~\ref{tab:paired}, Figure~\ref{fig:rounds}). The plain-rows variant has the best LeetCode
means, but its paired differences are within about one and a half standard errors of zero and it is lower on the held-out
set at 3 passes. The half-rewritten night 3 is the only variant that loses ground (1 pass, held-out), which suggests that
rows whose reasoning was written after the fact are worse teaching material than the model's own first-try reasoning.

\paragraph{The material was new; the model learned it; the tests did not move.} On 24 training answers held back from each
run, night 3 reduced the loss substantially (0.63 to 0.41 at 3 passes), while night 2, the control and the plain-rows run
left it essentially unchanged. So the model did fit the new, harder material in night 3, and this did not translate into
first-try accuracy on the tests. Conversely, night 1 itself produced its gain with little movement in this loss. Held-back
loss on self-generated data was not a useful predictor of benefit in either direction.

\section{What kind of change is this?}

Several observations point the same way. The night-1 gain did not grow with dose: 2 epochs on 2 winners per problem and 6
epochs on 4 winners gave gains that do not differ significantly. Further rounds with very different inputs land at the same
level. The visible changes after night 1 are behavioural: more replies finish inside the cap, replies are shorter at 1
pass, and efficient approaches appear earlier. The update is small, about 1\% of the norm of the attention weights of
twelve layers, learned from a few hundred examples.

Our reading is that one round of self-practice adjusts how the model uses abilities it already has, under the conditions it
was practised in, and that this adjustment is exhausted quickly. We did not find evidence that the model acquires new
problem-solving ability this way. Whether a larger trainable subspace, an order of magnitude more solved problems per
round, or stronger judges would change this is open.

\section{Limitations}

One model family and one model. A single small adapter configuration. Self-written judges with known weaknesses, so the
own-problem numbers are upper bounds; the outside test is small (208 problems) and its gain, while reproduced across
models, is a few points. A non-deterministic server, handled by repetition rather than removed. The drill result may partly
reflect the model's documented under-training at 1 pass. The second-round experiments explore four designs, not the space;
in particular we did not scale the number of problems per round or the size of the update. The first two drill rounds used
task families scripted by us; only later rounds are fully model-authored.

\section{Conclusion}

A variable-loop model can improve itself once with nothing but its own compute and a Python interpreter: it writes tasks and
checkers, solves them deeper or by repeated sampling, and distils the checked results into cheaper and somewhat better first
attempts. The deeper teacher and the checker are both necessary. On this setup the improvement does not repeat. We think the
one-step result is useful as a cheap, teacher-free tune-up for local models, and the plateau is the concrete problem to solve
next.

\paragraph{Release.} Code for task writing, sandboxed checking, search, repair, training and scoring, and the
model-written drills and problems, are available at\\ \url{https://github.com/canyon-tractian/varloop-self-practice}.

\end{document}